\documentclass[letterpaper, 10 pt, conference]{ieeeconf}

\IEEEoverridecommandlockouts  
\usepackage{microtype}
\usepackage{graphicx}
\usepackage{booktabs}
\usepackage{amsmath}
\usepackage{amssymb}
\usepackage{mathtools}
\usepackage{cite}
\usepackage[hidelinks]{hyperref}
\usepackage[capitalize]{cleveref}

\newcommand{\method}{WISP}

\title{\LARGE \bf
WISP: Dexterous Manipulation Policies from Scratch \\ via Weight Space Programming
}

\author{Ziqian Wang$^{*1}$, Haoyang Wu$^{*1}$, Fan Yang$^{*1}$, and Dmitry Berenson$^{1,2}$%
\thanks{$^{*}$Equal contribution.}%
\thanks{$^{1}$University of Michigan, Ann Arbor, MI, USA.}%
\thanks{$^{2}$Samsung Research America.}%
\thanks{This work was supported in part by the Office of Naval Research under grant N00014-24-1-2036, NSF grant IIS-2220876, and Samsung Research America.
This article solely reflects the opinions and conclusions of its authors and should not be interpreted as necessarily representing the official policies, either expressed or implied, of the sponsors.}%
}

\begin{document}

\maketitle
\thispagestyle{empty}
\pagestyle{empty}

\begin{abstract}
  Can a vision-language model (VLM) use its knowledge of a task to control a dexterous hand without being queried at every control step?
  We introduce \method{} (Weight-space Iterative Synthesis of Policies), in which a VLM designs a small neural network and writes its weights from scratch.
  During each rollout, the network controls the hand using joint and tactile feedback.
  Between rollouts, the VLM reviews camera images and sensor traces to revise the policy without gradients, demonstrations, rewards, or success labels.
  In simulation, \method{} used at most 32 rollouts per task and achieved success rates within 2.5 percentage points of those of proximal policy optimization on all three tasks, which required tens of thousands of rollouts.
  On real hardware, \method{} developed policies for six tasks in 2--13 rollouts (3.3--20 minutes) per task, with three policies succeeding in all 30 evaluation runs.
\end{abstract}

\section{Introduction}
\suppressfloats[t]
\begin{figure}[t]
\centering
\includegraphics[width=\columnwidth]{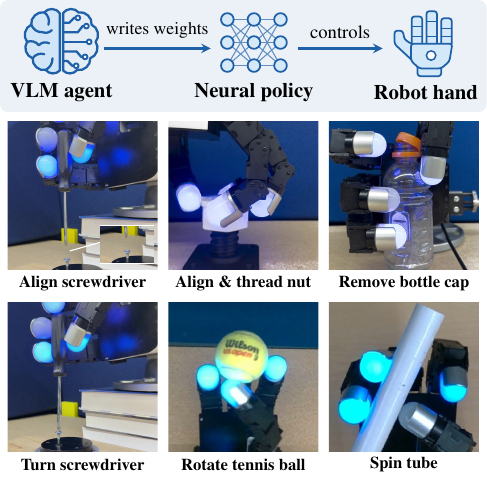}
\caption{\textbf{Six tasks on a real dexterous hand.}
A VLM agent writes the weights of a neural policy that controls the hand.
The agent developed each policy \textit{from scratch} in 2--13 rollouts (3.3--20 minutes) on hardware, without simulation or demonstrations.}
\label{fig:pull}
\end{figure}

Vision-language models (VLMs) encode broad knowledge about the physical world and can reason over language and images~\cite{singh2025openai, comanici2025gemini, bai2025qwen3}, which has motivated their use for robot control.
A common approach places the VLM in the control loop, where it selects the robot's action at every step.
This makes control slow, since every action waits for a query to the large model.
Robust execution in the real world, however, requires high-frequency closed-loop control.
For example, when an object starts to slip in the hand, the robot must sense the slip and adjust its fingers before the object falls.
In this work we explore how a robot can use the knowledge and reasoning of a VLM and still be controlled in a high-frequency closed loop.

To separate slow reasoning from fast control, recent systems pair a reasoning agent with a pretrained vision-language-action (VLA) or world-action model (WAM)\cite{team2025gemini, nvidia2026gr00t2, shi2025hi}. However, this interface limits how much of the VLM's knowledge reaches the controller. Even when the agent understands the physics of a failure, it can only steer a frozen black-box policy through prompts. Also, because VLAs and WAMs struggle to generalize beyond their training distribution, they bottleneck the agent itself, i.e. it is difficult to specify precise multi-finger coordination via prompts, especially for new tasks. Running a large VLA or WAM backbone also incurs high inference cost. 

Alternatively, agentic coding methods can be used to transfer the VLM's knowledge to a program for doing the task~\cite{lu2026aspire,liang2023code,fu2026cap}.
However, such programs typically react to feedback through explicit rules, and a revision often covers only the failure that was just observed~\cite{fu2026cap}.
This is difficult to scale to contact-rich manipulation, where contacts can change in many ways, and in our experiments the success rate of such programs decreases further when the object is disturbed.

We propose \method{} (Weight-space Iterative Synthesis of Policies), a minimal harness in which a VLM synthesizes and refines closed-loop neural network policies directly through real-world interaction. Between rollouts, the VLM revises the small network using frames, sensor traces, and the diagnosed outcome without any gradient calculations. During a rollout, the network controls the robot using live sensor feedback. The VLM is not used during a rollout. WISP does not use task-specific engineering or scaffolding--there are no reward functions, demonstrations, or simulators. Inside an isolated sandbox, the VLM only has access to basic numerical tools (for constructing network architectures and computing weight matrices) along with a concise specification of the task and hardware. Because WISP synthesizes a small neural network and does not use the VLM in the loop, each control step costs only a small forward pass, which allows for high-frequency closed-loop control.


The VLM agent and the policy network it writes thus act as a slow system and a fast system.
Between rollouts, the VLM agent reasons about the task and about what happened, while during a rollout the policy network alone controls the robot.
The interface between the two is the policy network itself.
There is no predefined set of skills or subgoals in between; the slow VLM agent decides which observations the fast policy network uses, what it remembers and how it reacts, and can change any of these after a rollout.

\method{} does not depend on a particular robot or task.
We evaluate it on dexterous manipulation, which generally demands closed-loop control: contacts change continuously during manipulation and a slip must be corrected within a fraction of a second.
We run the experiments in simulation and on a real robot.
On the real hand, with no simulator, the agent arrived at a policy that rotates a tennis ball after 4 rollouts and 3.3 minutes in total, and the final policy succeeded in all 30 evaluation runs.
For reference, reinforcement learning on the simulated version of this task needed about 155{,}000 rollouts.

In summary, our contributions are:
\begin{itemize}
  \item \method{}, a method in which a VLM agent writes the architecture and the weights of a neural network policy and improves them over a small number of rollouts, without gradients, reward functions or demonstrations.
  \item A deployment of \method{} on a real dexterous hand on challenging in-hand manipulation tasks, where the agent writes and improves a policy
        directly on hardware within 2 to 13 rollouts per task.
\end{itemize}


\section{Related Work}
\subsection{LLMs and VLMs for Robot Control}
\textbf{Weight Space Programming:}
Recent research has shown the possibility of using LLMs to edit the weights of a neural network policy~\cite{zhou2026prompted, chen2026agentmimic, takehi2026weightspace}.
However, these works either focus on editing the weights of a large pretrained network, or are only tested on simple tasks.
From a robotics perspective, how weight space programming can be used for dexterous manipulation tasks is still an open question.
In addition, it is an open question whether a VLM agent can directly write the weights of a neural network policy from scratch for a complex manipulation task, without editing an existing network such as a vision-language-action (VLA) model.

\textbf{VLM as Agent for Direct Control:}
Prior research has shown the possibility of directly using LLMs and VLMs to output robot actions~\cite{wang2024prompt, mirchandani2023large, yin2025context, yang2025embodiedbench}.
However, each action, or short sequence of actions, requires a query to the model, which makes control slow.
This is not suitable for relatively dynamic tasks, which require high-frequency closed-loop control.

\textbf{Code as Policy:}
Another line of research uses LLMs and VLMs to write code as the control policy rather than using neural networks~\cite{liang2023code, lu2026aspire, xiao2026enpire, fu2026cap}, which provides a faster interface for controlling the robot compared to direct control.
Although such programs can run in closed loop, they typically react to feedback through explicit conditions and thresholds, so the agent must anticipate each scenario and write a rule for it.
This is difficult in contact-rich dexterous manipulation, where contacts can change in many ways.
In contrast, a neural network maps all sensor readings jointly and continuously to actions, so it can also respond to states between those the agent anticipated.

\subsection{Hierarchical Policies for Robotics}
Recent hierarchical policies combine a high-level VLM that reasons about the task with a low-level VLA or WAM that controls the robot~\cite{team2025gemini,nvidia2026gr00t2,shi2025hi, intelligence2026pi07steerablegeneralistrobotic}.
These methods require a pretrained low-level model, and the VLM can influence it only through a predefined interface, such as language instructions or subgoals.
In \method{}, the VLM agent instead writes the low-level policy itself, so it can directly change how the policy maps observations to actions.

\begin{figure*}[t]
\centering
\includegraphics[width=\textwidth]{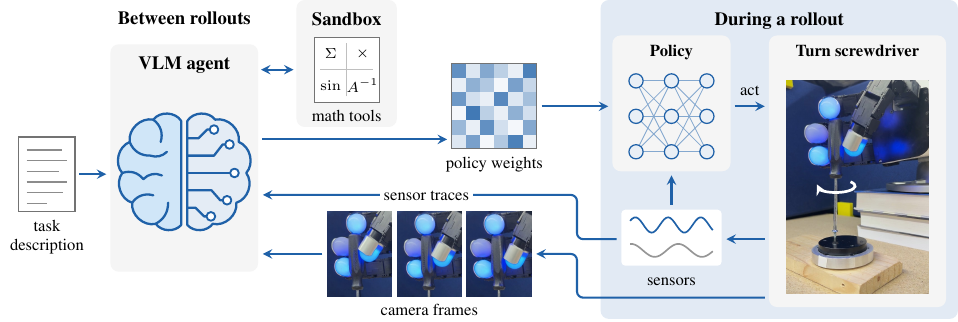}
\caption{\textbf{\method{} for screwdriver turning.}
Between rollouts, the VLM agent uses a numerical sandbox to design the policy network and compute its weights.
During a rollout, the network alone controls the hand using joint and fingertip feedback.
The three camera frames show the hand turning the screwdriver in a single rollout.
The agent receives the recorded images and sensor traces after the rollout and uses them to revise the policy.}
\label{fig:method}
\end{figure*}

\section{Problem Statement}
\label{sec:problem}

We consider a robot that operates in discrete time steps $t = 0, \dots, T-1$.
At each step the robot receives an observation $\mathbf{o}_t$ and executes an action $\mathbf{a}_t$.
A policy computes the action from the current observation and the observations and actions of the last $H$ steps, $\mathbf{a}_t = \pi_{\theta}(\mathbf{o}_{t-H:t}, \mathbf{a}_{t-H:t-1})$, where $\theta$ denotes the parameters of the neural network policy, which include \textit{both the network's architecture and the weights}.
A rollout starts from an initial state $\mathbf{s}_0 \sim \rho_0$ and produces a trajectory $\tau$.
The task is given as a natural-language description $\mathcal{L}$, which includes the condition for success.
We write $S(\tau \mid \mathcal{L}) \in \{0, 1\}$ for whether a trajectory satisfies this condition.
The robot's kinematic model $\mathcal{K}$ is also given.

The goal is to find a policy that maximizes the expected success,
\begin{equation}
  \max_{\theta} \; J(\theta), \qquad
  J(\theta) = \mathbb{E}_{\mathbf{s}_0 \sim \rho_0,\; \tau \sim \pi_{\theta}}
  \left[ S(\tau \mid \mathcal{L}) \right],
  \label{eq:objective}
\end{equation}
using at most $N$ rollouts on the robot.
After each rollout, its recording $\mathcal{D} = \{(\mathbf{o}_t, \mathbf{a}_t, \mathbf{I}_t)\}_{t=0}^{T-1}$ is available as feedback, where $\mathbf{I}_t$ is the image from a side camera that records the robot's interaction with the environment.
In this work we focus on tasks that can be done without visual inputs (i.e. in-hand manipulation) so the images are not part of the observation $\mathbf{o}_t$ and the policy does not receive them.

This setting is similar to reinforcement learning, where a policy is also optimized for an objective iteratively through trial and error.
We assume no reward function, no demonstrations and no model of the environment's dynamics are given.
We report the success rate of the final policy and the number of rollouts used to develop it within the budget $N$.
On hardware, we also measure elapsed time from the start of policy design to the selection of the final policy.
This problem is difficult for two reasons.
First, the space of $\theta$ is large, and only a small number of rollouts $N$ is available to search it.
Second, the feedback is not a scalar reward signal but unstructured data, images and sensor recordings, from which the cause of a failure has to be inferred.

\section{Method}
\label{sec:method}

\method{} (\cref{fig:method}) has two components: a VLM agent $\Pi$, which directly chooses the architecture and writes the weights of the policy $\theta$, and the policy network $\pi_{\theta}$, which controls the robot in a high-frequency closed loop.

\subsection{Writing and Revising the Policy}

As in reinforcement learning, the policy is improved by alternating between running it and updating it.
Let $\theta_i$ be the policy parameters in rollout $i$ and $\mathcal{D}_i$ the recording of that rollout.
After the rollout, the agent writes the next policy from its context $\mathcal{C}_i$, which contains the task description, the kinematic model of the robot (e.g., a URDF file), and all policies and recordings so far,
\begin{equation}
  \theta_{i+1} = \Pi(\mathcal{C}_i), \qquad
  \mathcal{C}_i = \left(\mathcal{L}, \mathcal{K}, \theta_1, \mathcal{D}_1, \dots, \theta_i, \mathcal{D}_i\right).
  \label{eq:update}
\end{equation}

For the first policy $\theta_1$, no interaction history is available, so the agent must determine the policy parameters from the task description and the kinematic model alone, relying on the prior knowledge of the VLM.

To write the policy parameters $\theta_{i+1}$ after rollout $i$, the agent examines the latest recording $\mathcal{D}_i$ together with the rest of its context $\mathcal{C}_i$.
The agent receives neither a success label nor a reward signal, and must infer the outcome of the rollout from the images $\mathbf{I}_t$ and the observations $\mathbf{o}_t$.
From these, it identifies the cause of a failure, for example that a finger was lifted before another finger established contact and supported the object, and revises the network to correct it.
To support this reasoning, the agent also has access to a Python sandbox with basic math and image tools, such as NumPy, SciPy, and Matplotlib.
The sandbox contains no simulation of the task, so a policy can only be tested by running it on the robot, which counts toward the budget $N$.
In our initial experiments, an agent without the sandbox restrictions performed comparably, but we could not rule out that it trained the policy with RL in a simulation of its own.
We therefore keep the sandbox, because we want to test whether a VLM agent can write the policy weights directly.
For the same reason, we instruct the agent not to train or fit the weights in the sandbox.
In addition, the agent could otherwise write a controller as code and fit the network to imitate it, which would reduce \method{} to code as policy.
Apart from this, the agent can use the sandbox freely.
It gives the agent the flexibility to run basic computations such as forward and inverse kinematics, and to perform motion planning when necessary, e.g., for finger gaiting in in-hand manipulation tasks.
However, too much freedom can be harmful.
When we also gave the agent internet access, it tried to write its own simulator, which was never accurate enough, and the performance became worse.

This update differs from a gradient update in two ways.
First, the agent can draw on its knowledge of physics and mathematics and its common-sense understanding of the task, acquired from internet-scale data, whereas typical RL formulations are usually limited to the experience collected in the rollouts.
Second, the update is not limited to small changes of the weights and can also modify the architecture of the network.

Because the agent writes the weights themselves, it is free to choose what to convey to the policy network.
This is different from recent hierarchical architectures, which are limited by the predefined interface between the high-level and the low-level policy, such as subgoals or language descriptions of sub-tasks.

The process ends when the agent decides that no further revision is needed or when the budget is exhausted, and the last policy is returned.
In the following sections, we refer to this process of iterative policy updates by the agent as \textit{agentic policy update}.

\subsection{Policy Network}
\label{sec:policy}

The policy network handles the low-level control of the robot.
It takes a sliding window of the current observation and the observations and actions of the last $H$ steps as input, $\mathbf{a}_t = \pi_{\theta}(\mathbf{o}_{t-H:t}, \mathbf{a}_{t-H:t-1})$.
The agent chooses the window length $H$ as part of the network architecture, and can change it when it revises the policy.
For example, in our experiments, the  observation $\mathbf{o}_t$ contains the robot proprioception and the contact forces measured by  fingertip sensors. 

Although the images $\mathbf{I}_t$ could also be given to the policy network, we do not consider this in the current implementation, because the agent can extract the necessary information from the images and encode it in the policy parameters before the rollout starts.
For example, when mating a nut onto a bolt, the policy network cannot observe where the bolt is.
The agent can see in the images that the nut is offset from the bolt, and change the weights so that the fingers move the nut to the correct position for the specific bolt. While this makes the network task-specific, it removes the burden of processing images from the network, allowing us to keep it small and fast.



\section{Experiments}
Our experiments aim to answer the following questions:
(1) How many fewer rollouts does \method{} need than reinforcement learning (RL) to learn the same task?
(2) How does \method{} compare with other agentic coding methods for robot control?
(3) How robust are the policies produced by \method{} to external disturbances?
(4) How many rollouts and how much time does \method{} need on a real hand, and how often does the resulting policy succeed?

\subsection{Simulation Experiments}
Though \method{} is capable of directly running on a real robot and does not require a simulator, we set up simulation experiments to evaluate the robustness and generalization of the policy network produced by \method{}. In addition, simulation provides a controlled environment to compare our method against other baselines.
\subsubsection{Experiment Setup}
We evaluate three manipulation tasks and a perturbed variant of the tennis ball task.
Each evaluation rollout has a 20\,s horizon (400 control steps at 20\,Hz).
We measure net rotation about the vertical axis, counting clockwise motion as positive when viewed from above.
Counterclockwise motion subtracts from the total.

\emph{Tennis ball spinning.} The hand starts palm up with a tennis ball resting on its fingertips.
The hand must retain the ball for the full 20\,s and rotate it by at least 3.14\,rad (half a turn).
We record a drop if the vertical distance from the middle finger's base joint to the ball's center ever falls below 125\,mm.

\emph{Nut turning.} The hand starts palm down above a hexagonal nut already threaded onto a vertical bolt.
Success requires tightening the nut by at least 12.57\,rad (two turns) relative to its initial orientation.

\emph{Screwdriver turning.} The hand initially grasps an upright Phillips screwdriver with its tip seated in the screw head.
The screwdriver can tilt, slip out of the recess, or fall.
Success requires at least 6.28\,rad (one turn) of net rotation of the screw itself. Rotation of the handle while disengaged does not count.

\emph{Tennis ball spinning with perturbations.} We repeat the ball task with the same success criterion in separate runs.
During both policy development and evaluation, we apply two perturbations per rollout at random times between 4 and 16\,s.
Each perturbation changes the ball's lateral velocity by 1\,m/s.

\textbf{Evaluation protocol.}
For each condition, we run \method{} and ASPIRE 10 times from scratch, similar to training an RL policy with multiple random seeds.
In each run, which we call a session, the agent has no access to the policies or recordings of the other sessions and uses up to 32 rollouts to obtain its final policy.
We evaluate each session's final policy on the same 16 held-out initial conditions for that task, yielding 160 evaluation rollouts per method and condition.
For each unperturbed task, we select the earliest saved PPO checkpoint with a success rate comparable to \method{} on the same 16 evaluation starts.
We report the cumulative training rollouts through that checkpoint and compute mean rotation over all evaluation rollouts, including failures.

For baselines, we consider: (1) ASPIRE~\cite{lu2026aspire}: a code-as-policy method that uses a VLM agent to write the code for controlling the robot. Similar to \method{}, it also iteratively improves the policy by rolling out the policy. (2) PPO: a classic reinforcement learning method that solves the same task of iteratively improving the policy through trial and error but without using a VLM agent. It is used to benchmark the efficiency of \method{} compared against RL.
\subsubsection{Experiment Results}

\begin{table*}[t]
\caption{Simulation results on three dexterous manipulation tasks.
The rollout count measures the interaction needed to obtain the final policy.
Median update time is the wall-clock time the agent takes to update the policy between two rollouts.
In the last block, the ball is perturbed both in the rollouts used to write the policy and in the evaluation.
The better success rate and mean rotation between \method{} and ASPIRE are in bold.}
\label{tab:sim}
\centering
\small
\setlength{\tabcolsep}{3pt}
\begin{tabular*}{\textwidth}{@{\extracolsep{\fill}}llrrrr@{}}
\toprule
Task & Method & Rollouts $\downarrow$ & Success rate (\%) $\uparrow$ & Mean rotation (rad) $\uparrow$ & Median update time (s) $\downarrow$ \\
\midrule
Tennis ball & \method{} (ours) & 32.0 & \textbf{67.50} & \textbf{9.71} & 9.65 \\
 & ASPIRE & 29.1 & 38.75 & 5.87 & 10.70 \\
\cmidrule{2-6}
 & PPO (oracle) & 154{,}941 & 68.75 & 17.59 & -- \\
\midrule
Nut & \method{} (ours) & 27.8 & \textbf{97.50} & \textbf{22.33} & 8.10 \\
 & ASPIRE & 23.2 & 88.13 & 15.80 & 9.05 \\
\cmidrule{2-6}
 & PPO (oracle) & 20{,}480 & 100.00 & 21.59 & -- \\
\midrule
Screwdriver & \method{} (ours) & 30.8 & \textbf{88.13} & \textbf{19.00} & 6.15 \\
 & ASPIRE & 18.6 & 60.00 & 7.91 & 8.05 \\
\cmidrule{2-6}
 & PPO (oracle) & 275{,}594 & 87.50 & 15.64 & -- \\
\midrule[0.15em]
Tennis ball + perturbations & \method{} (ours) & 32.0 & \textbf{71.88} & \textbf{8.93} & 10.10 \\
 & ASPIRE & 28.5 & 30.00 & 3.75 & 10.70 \\
\bottomrule
\end{tabular*}
\end{table*}

\Cref{tab:sim} shows the results on the three tasks.
\method{} reaches a success rate close to that of PPO on all three tasks, with a success rate difference of at most 2.5 percentage points, while using at most 32 rollouts instead of 20{,}480 to 275{,}594 rollouts.
The mean rotation of \method{} is comparable to that of PPO on nut turning and higher on the screwdriver, but on the tennis ball it is only 9.71\,rad, compared with 17.59\,rad for PPO.
On this task, \method{} therefore finds a policy that succeeds about as often as the PPO policy, but rotates the ball less and slower.

\method{} also achieves a higher success rate and a larger mean rotation than ASPIRE on every task.
The difference is largest on the tennis ball and the screwdriver, where the success rate is higher by about 28 percentage points.
The median time the agent takes to update the policy between rollouts is close for the two methods, with \method{} slightly faster on every task.
The VLM agent can end a session early if it judges the policy to be sufficient.
ASPIRE uses fewer rollouts on average because its agent stops earlier, although its final policies have a lower success rate.
Both methods use the same VLM, ChatGPT Astra 6.3, and the same observations, but the ASPIRE agent revises controller code, while the \method{} agent revises the neural policy.

With perturbations (\cref{tab:sim}), the success rate of ASPIRE decreases from 38.75\% to 30.00\% and its mean rotation decreases by 36\%.
In contrast, \method{} maintains its success rate (67.50\% without and 71.88\% with perturbations), and its mean rotation decreases by only 8\%.
These results suggest that a neural network written by the agent can respond to disturbances that are difficult to cover with the explicit rules of a program represented with code.

\subsection{Real-World Experiments}
\label{sec:real}

\begin{table}[t]
\caption{\textbf{Real-world results.}
Rollouts and time are those needed to obtain the final policy.
We then evaluated each fixed policy in 30 separate runs.}
\label{tab:real}
\centering
\small
\setlength{\tabcolsep}{3pt}
\begin{tabular*}{\columnwidth}{@{\extracolsep{\fill}}lrrr@{\hspace{2pt}}r@{}}
\toprule
Task & Rollouts & Time (min) & \multicolumn{2}{r@{}}{Success rate} \\
\midrule
Align screwdriver     & 13 & 20  & 11/30 & (36.7\%) \\
Turn screwdriver      & 11 & 15  & 26/30 & (86.7\%) \\
Align and thread nut  &  7 &  8  & 30/30 & (100\%) \\
Remove bottle cap     &  2 & 11  & 30/30 & (100\%) \\
Rotate tennis ball    &  4 & 3.3 & 30/30 & (100\%) \\
Spin tube             &  9 & 15  & 17/30 & (56.7\%) \\
\bottomrule
\end{tabular*}
\end{table}

\subsubsection{Experiment Setup}
We consider six tasks: aligning a screwdriver with a screw head, turning a screwdriver, mating and threading a nut, removing a bottle cap, spinning a tennis ball, and spinning a tube, as shown in \cref{fig:pull}.
The agent wrote and revised a separate policy directly on the hand, without a simulator.
The policy used joint and fingertip sensor readings during execution.
After each rollout, the agent reviewed camera images and sensor traces without receiving a reward or a success label.
We measured wall-clock time from the start of policy design to the selection of the final policy, including model reasoning, robot execution, and resets.
We excluded the 30 evaluation runs per task from both the rollout count and the elapsed time.
\subsubsection{Experiment Results}
The agent needed \mbox{2--13} rollouts and 3.3--20 minutes per task to obtain the final policy (\cref{tab:real}).
The hand rotated the tennis ball, aligned and threaded the nut, and removed the bottle cap in all 30 runs of each task.
It spun the tube in 17 of 30 runs.

We evaluated screwdriver alignment and turning as separate tasks.
Aligning the tip with the screw head required the most rollouts (13) and the most time (20 minutes).
The resulting policy succeeded in 11 of 30 runs (36.7\%).
The turning policy took 11 rollouts (15 minutes) and succeeded in 26 of 30 runs (86.7\%).

The hand first threaded the nut in rollout 5.
In rollout 7, the agent found a faster way to turn the nut using all four fingers.
The 8 minutes and the 30 successful evaluation runs in \cref{tab:real} refer to this four-finger policy.

Even the first policy, written before any interaction with the robot, produces motion that is visually close to that of the final policy, but it cannot yet establish and maintain the desired contacts.
Most of the later updates refine these contacts.

\section{Discussion and Limitations}
We presented \method{}, in which a VLM agent directly writes and revises the weights of a small neural network policy.
With at most 32 rollouts per task, \method{} reached success rates close to those of PPO in simulation and developed policies for six contact-rich tasks on a real dexterous hand.

Despite its flexibility, \method{} tends to produce policies that overfit to the conditions they were designed under.
When disturbances or changes to the environment appear at deployment that did not occur in the rollouts the agent used to revise the policy, the policy often fails.
The agent's pretrained knowledge alone is not enough for it to anticipate such changes and write a policy that is robust to them.
In addition, the policy has no image input yet, so information that the agent extracts from the images, such as the position of a bolt, is fixed in the weights, and the policy cannot adapt when the bolt is moved.

We aim to extend \method{} to longer tasks by having the agent write policies for successive subtasks.

\bibliography{example_paper}

@article{chen2026agentmimic,
  title={AgentMimic: Cross-Embodiment Transfer for Humanoid Whole-Body Control with Agentic Weight Editing},
  author={Chen, Jason and Nguyen, Toan and Wang, Yue and Seita, Daniel},
  journal={arXiv preprint arXiv:2612.12289},
  year={2026}
}

@article{zhou2026prompted,
  title={Prompted policy search: Reinforcement learning through linguistic and numerical reasoning in llms},
  author={Zhou, Yifan and Grover, Sachin and El Mistiri, Mohamed and Kalirathinam, Kamalesh and Kerhalkar, Pratyush and Mishra, Swaroop and Kumar, Neelesh and Gaurav, Sanket and Aran, Oya and Ben Amor, Heni},
  journal={Advances in Neural Information Processing Systems},
  volume={38},
  pages={23538--23592},
  year={2026}
}

@misc{takehi2026weightspace,
  title        = {{Sparks of Weight-Space Programming: LLMs can natively read \& write neural network weights}},
  author       = {Takehi, Rikiya and Teoh, Jayden and Zhang, Alex and Khattab, Omar},
  year         = {2026},
  month        = nov,
  howpublished = {\url{https://rikiyat.github.io/blog/weight-space-programming/}},
  note         = {Blog post}
}

@article{lu2026aspire,
  title={ASPIRE: Agentic/skills discovery for robotics},
  author={Lu, Runyu and Wu, Yubo and Kou, Ethan and Lin, Haotian and Fu, Letian and Xiao, Wenli and Mandlekar, Ajay and Xu, Yinzhen and Shi, Guanya and Goldberg, Ken and others},
  journal={arXiv preprint arXiv:2607.00272},
  year={2026}
}

@article{xiao2026enpire,
  title={ENPIRE: Agentic Robot Policy Self-Improvement in the Real World},
  author={Xiao, Wenli and Xie, Jia and Zhang, Tonghe and Lin, Haotian and Fu, Letian and Xue, Haoru and Lu, Jalen and Yang, Yi and Dai, Cunxi and Wang, Zi and others},
  journal={arXiv preprint arXiv:2606.19980},
  year={2026}
}

@article{fu2026cap,
  title={CaP-X: A framework for benchmarking and improving coding agents for robot manipulation},
  author={Fu, Letian and Yu, Justin and El-Refai, Karim and Kou, Ethan and Xue, Haoru and Huang, Huang and Xiao, Wenli and Wang, Guanzhi and Niu, Dantong and Li, Fei-Fei and others},
  journal={arXiv preprint arXiv:2603.22435},
  year={2026}
}

@inproceedings{liang2023code,
  title={Code as policies: Language model programs for embodied control},
  author={Liang, Jacky and Huang, Wenlong and Xia, Fei and Xu, Peng and Hausman, Karol and Ichter, Brian and Florence, Pete and Zeng, Andy},
  booktitle={2023 IEEE International conference on robotics and automation (ICRA)},
  pages={9493--9500},
  year={2023},
  organization={IEEE}
}

@inproceedings{wang2024prompt,
  title={Prompt a robot to walk with large language models},
  author={Wang, Yen-Jen and Zhang, Bike and Chen, Jianyu and Sreenath, Koushil},
  booktitle={2024 IEEE 63rd conference on decision and control (CDC)},
  pages={1531--1538},
  year={2024},
  organization={IEEE}
}

@article{team2025gemini,
  title={Gemini robotics 1.5: Pushing the frontier of generalist robots with advanced embodied reasoning, thinking, and motion transfer},
  author={Team, Gemini Robotics and Abdolmaleki, Abbas and Abeyruwan, Saminda and Ainslie, Joshua and Alayrac, Jean-Baptiste and Arenas, Montserrat Gonzalez and Balakrishna, Ashwin and Batchelor, Nathan and Bewley, Alex and Bingham, Jeff and others},
  journal={arXiv preprint arXiv:2510.03342},
  year={2025}
}

@techreport{nvidia2026gr00t2,
  title       = {{GR00T 2}: Scaling Robot Foundation Models for
                 Generalization, Dexterity, and Adaptation},
  author      = {{NVIDIA et al.}},
  institution = {NVIDIA},
  type        = {Whitepaper},
  year        = {2026},
  url         = {https://research.nvidia.com/labs/gear/gr00t-2/assets/gr00t2_whitepaper.pdf}
}

@inproceedings{
shi2025hi,
title={Hi Robot: Open-Ended Instruction Following with Hierarchical Vision-Language-Action Models},
author={Lucy Xiaoyang Shi and brian ichter and Michael Robert Equi and Liyiming Ke and Karl Pertsch and Quan Vuong and James Tanner and Anna Walling and Haohuan Wang and Niccolo Fusai and Adrian Li-Bell and Danny Driess and Lachy Groom and Sergey Levine and Chelsea Finn},
booktitle={Forty-second International Conference on Machine Learning},
year={2025},
url={https://openreview.net/forum?id=lNVHg9npif}
}

@article{singh2025openai,
  title={Openai gpt-5 system card},
  author={Singh, Aaditya and Fry, Adam and Perelman, Adam and Tart, Adam and Ganesh, Adi and El-Kishky, Ahmed and McLaughlin, Aidan and Low, Aiden and Ostrow, AJ and Ananthram, Akhila and others},
  journal={arXiv preprint arXiv:2601.03267},
  year={2025}
}

@article{comanici2025gemini,
  title={Gemini 2.5: Pushing the frontier with advanced reasoning, multimodality, long context, and next generation agentic capabilities},
  author={Comanici, Gheorghe and Bieber, Eric and Schaekermann, Mike and Pasupat, Ice and Sachdeva, Noveen and Dhillon, Inderjit and Blistein, Marcel and Ram, Ori and Zhang, Dan and Rosen, Evan and others},
  journal={arXiv preprint arXiv:2507.06261},
  year={2025}
}

@article{bai2025qwen3,
  title={Qwen3-vl technical report},
  author={Bai, Shuai and Cai, Yuxuan and Chen, Ruizhe and Chen, Keqin and Chen, Xionghui and Cheng, Zesen and Deng, Lianghao and Ding, Wei and Gao, Chang and Ge, Chunjiang and others},
  journal={arXiv preprint arXiv:2511.21631},
  year={2025}
}

@inproceedings{
mirchandani2023large,
title={Large Language Models as General Pattern Machines},
author={Suvir Mirchandani and Fei Xia and Pete Florence and brian ichter and Danny Driess and Montserrat Gonzalez Arenas and Kanishka Rao and Dorsa Sadigh and Andy Zeng},
booktitle={7th Annual Conference on Robot Learning},
year={2023},
url={https://openreview.net/forum?id=RcZMI8MSyE}
}

@inproceedings{yin2025context,
  title={In-context learning enables robot action prediction in llms},
  author={Yin, Yida and Wang, Zekai and Sharma, Yuvan and Niu, Dantong and Darrell, Trevor and Herzig, Roei},
  booktitle={2025 IEEE International Conference on Robotics and Automation (ICRA)},
  pages={8972--8979},
  year={2025},
  organization={IEEE}
}

@inproceedings{
yang2025embodiedbench,
title={EmbodiedBench: Comprehensive Benchmarking Multi-modal Large Language Models for Vision-Driven Embodied Agents},
author={Rui Yang and Hanyang Chen and Junyu Zhang and Mark Zhao and Cheng Qian and Kangrui Wang and Qineng Wang and Teja Venkat Koripella and Marziyeh Movahedi and Manling Li and Heng Ji and Huan Zhang and Tong Zhang},
booktitle={Forty-second International Conference on Machine Learning},
year={2025},
url={https://openreview.net/forum?id=DgGF2LEBPS}
}

@misc{intelligence2026pi07steerablegeneralistrobotic,
      title={${\pi}_{0.7}$: a Steerable Generalist Robotic Foundation Model with Emergent Capabilities}, 
      author={Physical Intelligence},
      year={2026},
      eprint={2604.15483},
      archivePrefix={arXiv},
      primaryClass={cs.LG},
      url={https://arxiv.org/abs/2604.15483}, 
}
\bibliographystyle{IEEEtran}

\end{document}